\documentclass[letterpaper]{article} 
\usepackage{aaai2027}  
\usepackage[hyphens]{url}  
\usepackage{graphicx} 
\usepackage{natbib}  
\usepackage{caption} 
\usepackage[ruled,vlined,noend]{algorithm2e}
\SetAlCapNameSty{textsc}
\newcommand{\AlgName}[1]{\textsc{#1}}

\usepackage{mathtools}

\usepackage{amssymb, amsmath, amsthm}

\usepackage{bm}
\usepackage{MnSymbol}
\usepackage[inline]{enumitem}

\usepackage{booktabs} 
\usepackage{multirow} 

\usepackage{subcaption}
\usepackage{tikz}
\usetikzlibrary{decorations.pathreplacing, arrows.meta}
\tikzset{
    runtimeplot/.style={
        x=0.48cm,
        y=0.48cm,
        every node/.style={
            font=\fontsize{9pt}{10.8pt}\selectfont
        }
    }
}

\newtheorem{theorem}{Theorem}

\theoremstyle{definition}
\newtheorem{definition}{Definition}
\newtheorem{example}{Example}
\newcommand{\myvdots}{\ \vdots\ }

\title{MeTeoR++: Parallel Materialisation of DatalogMTL Programs}
\author {
    Zhenxing Liu\textsuperscript{\rm 1}\equalcontrib,
    Dingqi Chen\textsuperscript{\rm 1}\equalcontrib,
    Yushan Li\textsuperscript{\rm 1},
    Jiayin Tian\textsuperscript{\rm 2},
    Hongming Cai\textsuperscript{\rm 1},
    Pan Hu\textsuperscript{\rm 1}\thanks{Corresponding author (pan.hu@sjtu.edu.cn)}
}
\affiliations {
    \textsuperscript{\rm 1}School of Computer Science, Shanghai Jiao Tong University, China\\
    \textsuperscript{\rm 2}School of Computer Science and Technology, Xi'an Jiaotong University, China
}
\begin{document}
\maketitle

\begin{abstract}
DatalogMTL combines Datalog with metric temporal logic (MTL) and enables expressive reasoning over temporal data. Several approaches have already been developed for DatalogMTL reasoning. However, to the best of our knowledge, few has considered the parallelisation of DatalogMTL reasoning algorithms. Indeed, reasoning in DatalogMTL is challenging and often involves complex rule matching and termination checking steps. In this paper, we make a first attempt towards developing a parallel reasoning algorithm that handles recursive DatalogMTL programs, allowing both rule matching and termination checking steps to proceed concurrently rather than in a serialised manner. Furthermore, we introduce a novel benchmark derived from real-world train timetables and featuring complex periodic structures. Experiments on publicly available and newly introduced datasets show that the performance of our approach improves significantly and consistently over the state-of-the-art approach, sometimes by orders of magnitude.

\end{abstract}

\section{Introduction}

DatalogMTL extends the well-known rule language Datalog \cite{DBLP:journals/tkde/CeriGT89} with metric temporal logic (MTL) \cite{DBLP:journals/rts/Koymans90}. Thanks to its capability to succinctly express temporal and recursive dependencies, DatalogMTL has found applications in various domains, including ontology-based query answering \cite{DBLP:journals/jair/BrandtKRXZ18,DBLP:conf/cikm/KalayciXRKC18}, stream reasoning \cite{DBLP:conf/aaai/WalegaKG19,DBLP:journals/ws/WalegaKWG23}, and temporal reasoning in the financial sector \cite{DBLP:conf/edbt/ColomboBCL23,DBLP:conf/edbt/NisslS22,mori-etal-2022-neural}, among others. 

The following example rule demonstrates how DatalogMTL can be used to verify the validity of a vaccine after it has been transported.
\begin{equation}
Valid(v)\gets Arrives(v) \land \boxminus_{[0,24]} TempInRange(v)
\end{equation}
The rule states that, at any time point $t$, if a vaccine $v$ arrives at its destination, expressed as $Arrives(v)$, and its temperature has remained within the required range throughout the past 24 time units, expressed as $\boxminus_{[0,24]} TempInRange(v)$, then the vaccine $v$ can be regarded as valid, expressed as $Valid(v)$.


 One of the main reasoning tasks considered in DatalogMTL is fact entailment, which involves checking whether a program-dataset pair $(\Pi,\mathcal{D})$ logically entails a given temporal fact. The task can be implemented using top-down or bottom-up approaches, or a combination of the two. One typical top-down approach is based on Büchi automata: it ensures correctness but incurs high reasoning costs. Therefore, efforts have been made to devise efficient bottom-up (or materialisation-based) approaches. The vadalog system ~\cite{DBLP:conf/ruleml/BellomariniBNS22} implements such an approach, but it may not terminate due to recursion. The MeTeoR system ~\cite{DBLP:conf/aaai/WangHWG22} combines bottom-up and top-down approaches, but only resorts to the top-down approach when necessary. To reduce redundant computations in bottom-up reasoning, a semina\"ive materialisation procedure for DatalogMTL has been devised, which ensures that each rule instance considered in the current round of reasoning must involve at least one temporal fact derived in the last round~\cite{DBLP:conf/ruleml/WangWG22}. More recently, magic set rewriting ~\cite{DBLP:conf/aaai/WangZWWWC025}, which simulates top-down evaluation via bottom-up reasoning, has been extended to support DatalogMTL reasoning.

Parallel materialisation is a natural way to improve the efficiency and scalability of bottom-up reasoning, and it has been implemented in many modern Datalog engines such as LogicBlox~\cite{DBLP:conf/sigmod/ArefCGKOPVW15}, Soufflé~\cite{DBLP:journals/concurrency/JordanSZS22}, RDFox~\cite{DBLP:conf/semweb/NenovPMHWB15}, FVlog~\cite{DBLP:conf/aaai/SunKGM25},  GPULog~\cite{DBLP:conf/asplos/SunSGKM25}, and
FlowLog~\cite{DBLP:journals/pvldb/ZhaoYRFFK25}. However, less effort has been made to parallelise reasoning in DatalogMTL. In fact, the only work we are aware of is that of~\citet{DBLP:conf/cscwd/Zhang0CJ24}, which exploits both rule-level and fact-level parallelisation for DatalogMTL reasoning. However, this work targets at only nonrecursive DatalogMTL programs, which substantially limits the applicability of the approach. A key feature of DatalogMTL is that it is able to express recursive dependencies.

To fill this gap, in this paper, we make a first attempt towards developing a parallel reasoning algorithm for recursive DatalogMTL. Our key contributions can be summarised as follows. First, we design and implement a parallel algorithm that supports the concurrent execution of rule matching and termination checking, two most time consuming computation steps in a DatalogMTL materialisation algorithm. Second, we propose an optimised period-identification procedure for termination checking that substantially reduces redundant comparisons and computational overhead. Third, we construct a new benchmark based on real-world train timetable data. Unlike existing datasets that mainly contain simple periodic structures, our benchmark introduces more complex temporal regularities and provides a more challenging testbed for evaluating the performance of DatalogMTL reasoning algorithms. In our experiments, the proposed algorithm parallelises well, and it significantly outperforms the state-of-the-art approach both on publicly available datasets and on the newly proposed one. 

\section{Preliminaries}
In this section, we briefly recapitulate the syntax and semantics of DatalogMTL, and review key details of the state-of-the-art materialisation procedure for DatalogMTL reasoning.
\subsubsection{Syntax of DatalogMTL}
Throughout the paper, we assume that the
timeline consists of rational numbers. 
A time interval is a set of continuous time points $\varrho$ of the form $\langle t_1, t_2\rangle$, where $t_1\in \mathbb{Q}  \cup  \{-\infty\}$, $t_2\in\mathbb{Q}\cup\{ \infty\}$, $\langle$ is $[$ or $($ and likewise $\rangle$ is $]$ or $)$.
An interval is bounded if both of its endpoints are rational numbers, i.e., neither $\infty$ nor $-\infty$. 
When it is clear from the context, we may abuse the distinction between intervals (i.e. sets of time points) and their representation $\langle t_1, t_2\rangle$.
If $\varrho=\langle t_1,t_2\rangle$, let $\varrho^-=t_1$ and $\varrho^+ = t_2$. 

A term is either a variable or a constant. 
A relational atom is an expression $R(\bm{t})$, where $R$ is a predicate and $\bm{t}$ is a tuple of terms of arity matching that of $R$. Metric atoms extend relational atoms by allowing operators from metric temporal logic (MTL), namely $\boxplus_\varrho$, $\boxminus_\varrho$,
$\diamondplus_\varrho$, 
$\diamondminus_\varrho$, 
$\mathcal{U}_\varrho$, and $\mathcal{S}_\varrho$, where $\varrho$ is an interval. Formally, metric atoms, $M$, are   generated by the  grammar
\begin{align*}
    M ::= &\bot \mid \top \mid R(\bm{t}) \mid \boxplus_{\varrho}M \mid \boxminus_{\varrho}M \mid \diamondplus_{\varrho}M \mid \diamondminus_{\varrho}M \mid {}\\ 
    & M\mathcal{U}_{\varrho}M \mid M \mathcal{S}_{\varrho} M,
\end{align*}
where $\top$ and $\bot$ are the constants representing truth and falsehood, respectively, and $\varrho$ is any arbitrary interval containing only nonnegative rationals. 
A DatalogMTL rule, $r$,  is of the form
\begin{align*}
    M' \leftarrow M_1 \land M_2\land \dots \land M_n, \quad \text{for $n \geq 1$},
\end{align*}
where each $M_i$ is a metric atom and $M'$ is a metric atom not mentioning $\bot$, $\diamondplus$, $\diamondminus$, $\mathcal{U}$, and $\mathcal{S}$. 
Metric atom $M'$ and the set ${\{M_i \mid i \in \{1, \dots , n\} \}}$ are the head and body of $r$, denoted as $head(r)$ and $body(r)$, respectively. 

A rule $r$ is safe if each variable in its head appears also in its body. A program $\Pi$ is a finite set of safe rules. A substitution ${\sigma}$ is a mapping of finitely many variables to constants. For $\alpha$ an expression (e.g., an atom, a rule, or a program thereof), ${\alpha\sigma}$ is the result of replacing each occurrence
of a variable $x$ in $\alpha$ with $\sigma(x)$, if the latter is defined.
An expression is ground if it mentions no variable. A fact is of the form $R(\bm{t})@\varrho$, where $R(\bm{t})$ is a ground relational atom, $\varrho$ is an interval, and $@$ indicates that the preceding atom holds over the time interval that follows.
A dataset $\mathcal{D}$ is a finite set of facts. 
If all the intervals a dataset (resp., a program) mentions are bounded, then the dataset (resp., the program) is bounded. Our work focuses on bounded datasets and programs.
\subsubsection{Semantics of DatalogMTL}
A DatalogMTL interpretation $\mathfrak{I}$ is a function that maps each time point $t \in \mathbb{Q}$ to a set of ground relational atoms (essentially to atoms that hold at $t$).
For a time point $t\in\mathbb{Q}$, if $R(\bm{t})$ belongs to this set, we write ${\mathfrak{I}, t \models R(\bm{t})}$. 
This extends to the ground metric atoms as presented in Table~\ref{tab:semantable}.
\begin{table}[b]
    \centering
    \setlength{\tabcolsep}{3pt}
\begin{tabular}{|lll|}
    \hline
    $\mathfrak{I}, t  \vDash \top$& & \text{for every $t \in \mathbb{Q}$}  \\
    $\mathfrak{I}, t  \vDash \bot$ && \text{for no $t \in \mathbb{Q}$}\\
     $\mathfrak{I}, t \vDash \boxplus_\varrho M$ & \text{iff} &
    \text{$\mathfrak{I}, t_1 \vDash M$ for all
    $t_1 $ s.t. $t_1-t \in \varrho$}\\
     $\mathfrak{I}, t \vDash \boxminus_\varrho M$ & \text{iff}&  \text{$\mathfrak{I}, t_1 \vDash M$ for all $t_1$ s.t. $t-t_1 \in \varrho$}\\
     $\mathfrak{I}, t \vDash \diamondplus_\varrho M$ & \text{iff}&  \text{$\mathfrak{I}, t_1 \vDash M$ for some $t_1 $ s.t. $t_1-t \in \varrho$}\\
     $\mathfrak{I}, t \vDash \diamondminus_\varrho M$ & \text{iff}&  \text{$\mathfrak{I}, t_1 \vDash M$ for some $t_1 $ s.t. $t-t_1 \in \varrho$}\\
     $\mathfrak{I}, t \vDash M_2 \mathcal{U}_\varrho M_1$ & \text{iff} &  \text{$\mathfrak{I}, t_1 \vDash M_1$ for some  $t_1$ s.t. $t_1 - t \in \varrho$,} \\
    &&     \text{and $\mathfrak{I}, t_2 \vDash M_2$ for all  $t_2 \in (t, t_1)$}\\    
     $\mathfrak{I}, t \vDash M_2 \mathcal{S}_\varrho M_1$ & \text{iff} &  \text{$\mathfrak{I}, t_1 \vDash M_1$ for some $t_1$ s.t. $t - t_1 \in \varrho$,} \\ 
    &&  \text{and $\mathfrak{I}, t_2 \vDash M_2$ for all $t_2 \in (t_1, t)$}
    \\\hline
\end{tabular}
    \caption{Semantics for ground metric atoms}
    \label{tab:semantable}
\end{table}

An interpretation $\mathfrak{I}$ satisfies a fact $R(\bm{t})@\varrho$, denoted as  ${\mathfrak{I}\models R(\bm{t})@\varrho}$, if ${\mathfrak{I}, t \vDash R(\bm{t})}$ for each ${t \in \varrho}$. An interpretation $\mathfrak{I}$ is a model of a dataset $\mathcal{D}$, written $\mathfrak{I}\models\mathcal{D}$, if it satisfies every fact in $\mathcal{D}$.
An interpretation $\mathfrak{I}$ satisfies a ground rule $r_0$ if ${\mathfrak{I}, t \vDash body(r_0)}$ implies ${\mathfrak{I}, t \vDash head(r_0)}$ for each ${t \in \mathbb{Q}}$. 
A ground rule $r_0$ is an instance of a rule $r$ if there is a substitution $\sigma$ such that $r_0 = r\sigma$. An interpretation $\mathfrak{I}$ satisfies a rule $r$, if it satisfies all ground instances of $r$,
and it is a model of a program $\Pi$, if it satisfies all rules in $\Pi$.
$\mathfrak{I}$ is a model of a pair $(\Pi, \mathcal{D})$ if $\mathfrak{I}$ is both a model of $\mathcal{D}$ and a model of $\Pi$ . 
A program-dataset pair $(\Pi, \mathcal{D})$ entails a fact $R(\bm{t})@\varrho$, written $(\Pi, \mathcal{D}) \models R(\bm{t})@\varrho$, if all models of $(\Pi, \mathcal{D})$ satisfy $R(\bm{t})@\varrho$. 
An interpretation $\mathfrak{I}$ contains another interpretation $\mathfrak{I}'$, written $\mathfrak{I}' \subseteq \mathfrak{I}$, if $\mathfrak{I}',t \models R(\bm{t})$ implies $\mathfrak{I},t\models R(\bm{t})$ for each ground relational atom $R(\bm{t})$ and each $t\in\mathbb{Q}$; moreover, $\mathfrak{I}=\mathfrak{I'}$ if they contain each other.
An interpretation $\mathfrak{I}$ is the least in a set of interpretations $\bm{\mathfrak{I}}$, if $\mathfrak{I}\in\bm{\mathfrak{I}},\text{ and } \forall\mathfrak{I}'\in\bm{\mathfrak{I}}$, $\mathfrak{I}\subseteq\mathfrak{I}'$. Similarly, $\mathfrak{I}$ is the greatest in $\bm{\mathfrak{I}}$, if $\mathfrak{I}\in\bm{\mathfrak{I}},\text{ and } \forall\mathfrak{I}'\in\bm{\mathfrak{I}}$, $\mathfrak{I}'\subseteq\mathfrak{I}$. 
Each dataset $\mathcal{D}$ has a unique least interpretation
$\mathfrak{I}_{\mathcal{D}}$ such that $\mathfrak{I}_{\mathcal{D}}$ is the least in the set of all models of $\mathcal{D}$.
For interpretations $\mathfrak{I}_1$, $\mathfrak{I}_2$, and $\mathfrak{I}_3$, we write $\mathfrak{I}_3 = \mathfrak{I}_1 \cup \mathfrak{I}_2$ if $\mathfrak{I}_3$ is the least in $\{\mathfrak{I}\mid \mathfrak{I}_1 \subseteq \mathfrak{I} \text{ and } \mathfrak{I}_2 \subseteq \mathfrak{I}\}$, 
and we write $\mathfrak{I}_3 = \mathfrak{I}_1 \cap \mathfrak{I}_2$, if $\mathfrak{I}_3$ is the greatest in $\{\mathfrak{I}\mid \mathfrak{I} \subseteq \mathfrak{I}_1\text{ and } \mathfrak{I} \subseteq \mathfrak{I}_2\}$. 
The empty interpretation $\mathfrak{I}_{\emptyset}$ maps $t$ to $\emptyset$ for each $t\in\mathbb{Q}$, and it is contained by any interpretation. 
Finally, we write $\mathfrak{I}_3 = \mathfrak{I}_1-\mathfrak{I}_2$, if $\mathfrak{I}_3$ is the greatest in $\{\mathfrak{I}\mid \mathfrak{I}\subseteq\mathfrak{I}_1, \mathfrak{I}\cap\mathfrak{I}_2=\mathfrak{I}_{\emptyset}\}$.


\subsubsection{Materialisation for DatalogMTL}


We now briefly discuss how materialisation-based reasoning works for DatalogMTL with bounded intervals. To this end, we first introduce a few additional notations that will facilitate our discussion. For $\mathcal{D}$ a dataset, $t_{\mathcal{D}}^-$ and $t_{\mathcal{D}}^+$ denote the minimal and maximal interval endpoints appearing in $\mathcal{D}$, respectively, and $t_{\mathcal{D}}^- = t_{\mathcal{D}}^+ = 0$ if $\mathcal{D}$ mentions no numbers. Moreover, the depth of a rule $r$, written $\mathsf{depth}(r)$, is defined as the sum of right endpoints of all intervals appearing in the operators of $r$, and $\mathsf{depth}(r) = 0$ if $r$ mentions no intervals; for $\Pi$ a program, $\mathsf{depth}(\Pi)$ is the maximum depth of its rules.

The immediate consequence operator $T_\Pi$ for a program $\Pi$ is the function that maps an interpretation $\mathfrak{I}$ to the least interpretation $T_\Pi(\mathfrak{I})$ containing $\mathfrak{I}$ and satisfying the following: for each $r_0$ a ground rule instance of a rule in ${\Pi}$ and each $t$ a time point, ${\mathfrak{I}, t \vDash body(r_0)}$ implies ${T_\Pi(\mathfrak{I}), t \vDash head(r_0)}$. For a program $\Pi$ and a dataset $\mathcal{D}$, a transfinite sequence of interpretations $T^\alpha_\Pi(\mathfrak{I}_\mathcal{D})$ can be defined for ordinals $\alpha$ by successively applying $T_\Pi$, the immediate consequence operator for $\Pi$, to $\mathfrak{I}_\mathcal{D}$, the unique least model for $\mathcal{D}$, as follows:
\begin{enumerate*}[label=(\roman*)]
\item $T^0_\Pi(\mathfrak{I}_\mathcal{D}) = \mathfrak{I}_\mathcal{D}$,
\item $T^{\alpha+1}_\Pi(\mathfrak{I}_\mathcal{D}) = T_\Pi(T^\alpha_\Pi(\mathfrak{I}_\mathcal{D}))$ for $\alpha$ an ordinal, and
\item $T^\alpha_\Pi(\mathfrak{I}_\mathcal{D}) = \bigcup_{\beta<\alpha} T^\beta_\Pi(\mathfrak{I}_\mathcal{D})$ for $\alpha$ a limit ordinal
\end{enumerate*};
the canonical model $\mathfrak{C}_{\Pi,\mathcal{D}}$ of $\Pi$ and $\mathcal{D}$ is the interpretation $T^{\omega_1}_\Pi(\mathfrak{I}_\mathcal{D})$ with $\omega_1$ the first uncountable ordinal. In fact, $\mathfrak{C}_{\Pi,\mathcal{D}}$ is the least model of $\Pi$ and $\mathcal{D}$~\cite{DBLP:conf/aaai/BrandtKKRXZ17}.

For an interpretation $\mathfrak{I}$ and an interval $\varrho$, the projection $\mathfrak{I}\mid_{\varrho}$ of $\mathfrak{I}$ over $\varrho$ is the interpretation that coincides with $\mathfrak{I}$ on $\varrho$ and maps all relational atoms to false outside $\varrho$. 
Moreover, an interpretation $\mathfrak{I}$ is a shift of another interpretation $\mathfrak{I}'$, if there is a rational number $s$ such that for each $R(\bm{t})$ a ground relational atom and each $t$ a time point, $\mathfrak{I}', t\models R(\bm{t})$ implies $\mathfrak{I}, t+s\models R(\bm{t})$, and vice versa. Finally, for a given program $\Pi$ and a dataset $\mathcal{D}$, we are not interested in dealing with arbitrary rational number time points on the time line; instead, it is sufficient to handle time points that are somewhat related to those appearing in $\Pi$ and $\mathcal{D}$. This is formalised by the notion of $(\Pi, \mathcal{D})$-ruler. Concretely, $(\Pi, \mathcal{D})$-ruler is the set of time points of the value $t + i \times div(\Pi)$, where $t$ is an endpoint mentioned in $\mathcal{D}$ and $i$ is an integer, and $div(\Pi) = 1/k$ , with $k$ being the product of all denominators
in the rational endpoints mentioned in $\Pi$; for generality, $k = 1$ and $div(\Pi) = 1$ if $\Pi$ has no mention of rational endpoints.

We are now ready to define the notions of saturated interpretation and unfolding, which are key components for finitely representing the materialisation of a bounded program-dataset pair. 

\begin{definition} \label{def:saturated}
    For a program $\Pi$ and a dataset ${\mathcal{D}}$, interpretation $\textit{T}_{\Pi}^{k}(\mathfrak{I}_{\mathcal{D}})$ is saturated if there exist closed intervals $\varrho_1,\varrho_2,\varrho_3$ and $\varrho_4$ of length $2\mathsf{depth}(\Pi)$, whose endpoints are located on the $(\Pi,\mathcal{D})$-ruler and satisfy $\varrho_1^+<\varrho_2^+ \leq t_{\mathcal{D}}^-$ and $t_{\mathcal{D}}^+ \leq \varrho_{3}^-<\varrho_{4}^-$, and such that the following properties hold:
    \begin{itemize}
        \item $\textit{T}_{\Pi}^{k}(\mathfrak{I}_{\mathcal{D}})$ satisfies $\Pi$ in $[\varrho_1^-,\varrho_4^+]$;
        \item $\textit{T}_{\Pi}^{k}(\mathfrak{I}_{\mathcal{D}}) \mid_{\varrho_1}$ and $\textit{T}_{\Pi}^{k}(\mathfrak{I}_{\mathcal{D}}) \mid_{\varrho_3}$ are shifts of $\textit{T}_{\Pi}^{k}(\mathfrak{I}_{\mathcal{D}}) \mid_{\varrho_2}$  and $\textit{T}_{\Pi}^{k}(\mathfrak{I}_{\mathcal{D}}) \mid_{\varrho_4}$,respectively.
    \end{itemize}
    $[\varrho_1^-,\varrho_2^-)$ and $(\varrho_3^+,\varrho_4^+]$ are often referred to as the left period, written ${\varrho_\mathsf{left}}$, and the right period, written ${\varrho_\mathsf{right}}$, of the interpretation $\textit{T}_{\Pi}^{k}(\mathfrak{I}_{\mathcal{D}})$, respectively.
\end{definition}
\begin{definition} \label{def:unfolding}
    The ($\varrho_\mathsf{left},\varrho_\mathsf{right}$)-unfolding of a saturated interpretation $\textit{T}_{\Pi}^{k}(\mathfrak{I}_{\mathcal{D}})$ with periods ($\varrho_\mathsf{left},\varrho_\mathsf{right}$) is the interpretation $\mathfrak{C}$ such that:
    \begin{itemize}
        \item $\mathfrak{C}\mid_{[\varrho_\mathsf{left}^-,\varrho_\mathsf{right}^+]}=\textit{T}_{\Pi}^{k}(\mathfrak{I}_{\mathcal{D}})\mid_{[\varrho_\mathsf{left}^-,\varrho_\mathsf{right}^+]}$,
        \item $\mathfrak{C}\mid_{\varrho_\mathsf{left}-n\cdot\lvert \varrho_\mathsf{left} \rvert}$ is a shift of $\textit{T}_{\Pi}^{k}(\mathfrak{I}_{\mathcal{D}})\mid_{\varrho_\mathsf{left}}$, for any $n \in \mathbb{N}$,
        \item $\mathfrak{C}\mid_{\varrho_\mathsf{right}+n\cdot\lvert \varrho_\mathsf{right} \rvert}$ is a shift of $\textit{T}_{\Pi}^{k}(\mathfrak{I}_{\mathcal{D}})\mid_{\varrho_\mathsf{right}}$, for any $n \in \mathbb{N}$.
    \end{itemize}
\end{definition}


It has been shown that for an arbitrary pair of bounded program and dataset $(\Pi,\mathcal{D})$, there exists $k \in \mathbb{N}$ and intervals ${\varrho_\mathsf{left}}$ and ${\varrho_\mathsf{right}}$ such that $\textit{T}_{\Pi}^{k}(\mathfrak{I}_{\mathcal{D}})$ is a saturated interpretation with periods $(\varrho_\mathsf{left},\varrho_\mathsf{right})$, and the $(\varrho_\mathsf{left},\varrho_\mathsf{right})$-unfolding of $\textit{T}_{\Pi}^{k}(\mathfrak{I}_{\mathcal{D}})$ coincides with $\mathfrak{C}_{\Pi,\mathcal{D}}$, the canonical model of ${\Pi}$ and ${\mathcal{D}}$~\cite{DBLP:conf/aaai/WalegaZWG23}. Intuitively speaking, a saturated interpretation finitely represents the canonical model of a program and a dataset. 
At the dataset level, let $\mathcal D_{\mathsf{sat}}$ be a finite dataset representing this saturated interpretation, that is, $\mathfrak I_{\mathcal D_{\mathsf{sat}}}=\textit{T}_{\Pi}^{k}(\mathfrak I_{\mathcal D})$. The triple $(\mathcal D_{\mathsf{sat}},\varrho_{\mathsf{left}},\varrho_{\mathsf{right}})$ then finitely represents $\mathfrak C_{\Pi,\mathcal D}$, since unfolding $\mathfrak I_{\mathcal D_{\mathsf{sat}}}$ according to the two periods reconstructs the canonical model. 
Based on this result, practical reasoning constructs $(\mathcal D_{\mathsf{sat}},\varrho_{\mathsf{left}},\varrho_{\mathsf{right}})$ by alternating materialisation with period identification: each iteration first applies the immediate consequence operator $T_\Pi$ once to extend the current dataset and then invokes the period identification procedure to search the resulting materialisation for $\varrho_{\mathsf{left}}$ and $\varrho_{\mathsf{right}}$. Once the periods of a saturated interpretation are identified, the current dataset is taken as $\mathcal D_{\mathsf{sat}}$; the process also terminates if applying $T_\Pi$ derives no new facts, indicating that a fixpoint has been reached.

\section{Motivation}
In this section, we first use an example to provide readers with intuitions as to how DatalogMTL materialisation works in a serialised manner. Then, we outline key challenges in designing an efficient parallel algorithm for DatalogMTL materialisation and discuss at a high level how the proposed approach addresses these challenges.

\begin{example}
\label{ex:parallel-efficiency}

Let program $\Pi$ consist of the following rules:
\begin{align}
    \boxplus_{[0,1]}A(x) &\gets \boxminus_{[2,3]} A(x), \\
    \boxplus_{[0,1]}B(x) &\gets \boxminus_{[4,5]} B(x), \\
    \boxplus_{[0,1]}C(x) &\gets \boxminus_{[6,7]} C(x).
\end{align}
Let the input dataset be
\begin{equation*}
    E_0=\{A(a)@[0,1], B(a)@[0,1], C(a)@[0,1]\}.
\end{equation*}
Now consider the sequential DatalogMTL materialisation algorithm by~\citet{DBLP:conf/aaai/WalegaZWG23}. The algorithm would repeatedly apply these three rules to the growing set of materialised facts. After each reasoning round, fact derivation is suspended while the period detection procedure is invoked. Following Definition~1, period identification computes $\varrho_{\mathsf{right}}$ by finding two intervals $\varrho_3$ and $\varrho_4$, each of length $2\mathsf{depth}(\Pi)= 2\times(1+7)=16$, whose corresponding sets of facts are shifts of each other. Since $t_{E_0}^{+} \leq \varrho_3^-<\varrho_4^-$ must hold according to Definition~1, the earliest possible witnesses in this example are $\varrho_3=[1,17]$ and $\varrho_4=[106,122]$, yielding $\varrho_{\mathsf{right}}=(17,122]$. Thus, only after 40 rounds, when facts in $[0,122]$ have become stable, can the period identification procedure finally determine the right period $(17,122]$. Then, $\mathcal D_{\mathsf{sat}}$ is the current finite materialisation, $\varrho_{\mathsf{right}}=(17,122]$, and $\varrho_{\mathsf{left}}=\emptyset$ since no facts are derived on the left. 

\end{example}

In developing a parallel algorithm for DatalogMTL materialisation, two major challenges arise. First, the materialisation of recursive DatalogMTL programs may be infinite. Computing a finite representation of such a materialisation involves alternating between fact derivation and period identification, two steps that are dependent on each other. Fact derivation depends on period detection to terminate early; the execution of period detection depends on a temporarily stable set of derived facts. It is unclear how these two steps can be coordinated in a parallel setting without blocking each other. Second, different from the Datalog materialisation process that never requires modifying already derived facts, DatalogMTL materialisation may derive facts that overlap with existing ones, which essentially requires modification of existing facts, potentially leading to excessive locking on the materialised dataset in the parallel setting.


Our approach addresses the first challenge by carefully devising an intricate mechanism that allows fact derivation and period detection to run concurrently. To efficiently distribute workload, our algorithm parallelise derivation at the level of facts; in addition, while fact derivation and period detection do not block each other, the way period detection is triggered mimics the behaviour of a serialised algorithm, ensuring that period detection is performed at the right frequency. To address the second challenge, an append-only concurrent data structure is used to store the derived facts, and fact coalescing only takes place when the algorithm ends. 

\begin{algorithm}[!b]
\DontPrintSemicolon
\LinesNumbered
\SetAlgoNoEnd
\SetAlgoNoLine
\caption{\textnormal{Parallel Materialisation Algorithm}}
\label{algo:parallel_reasoning_period_detection}

\SetKwInput{Input}{Input}
\SetKwInput{Output}{Output}
\SetKwInput{Global}{Global variables}

\Input {A bounded program $\Pi$, a bounded input dataset $\mathcal D_0$, and the number of workers $W$}


\vspace{1em}


$\mathcal D \gets \emptyset$, \quad $\varrho_{\mathsf{left}} \gets \emptyset$, \quad  $\varrho_{\mathsf{right}} \gets \emptyset$,  \quad $Q \gets \emptyset$ \label{alg:main:firstinit}

$c \gets 0, \quad h \gets 0, \quad L \gets 0, \quad s \gets \mathsf{False}$ \label{alg:main:secondinit}

\For{\textnormal{each fact} $F \in \mathcal D_0$}{
    \AlgName{EnqueueFact}$(F,0)$
}
\For{\textnormal{each} $i$ \textnormal{with} $0 \leq i < W$}{
    Asynchronously call \AlgName{WorkerThread}$(i,\Pi)$
}

Asynchronously call \AlgName{DetectorThread}$(\Pi)$

Wait until all worker and detector threads terminate



\end{algorithm}

\section{Parallel Reasoning Approach}

In this section, we first present our approach to parallel DatalogMTL materialisation, and then we introduce an optimised procedure for period identification. 

\subsubsection{Parallel Algorithm}

At a high level, our parallel algorithm concurrently performs rule matching and period detection. To evenly split workload, as far as rule matching is concerned, parallelisation is achieved at the level of facts. That is, when a new fact is derived, the task of deriving all its consequences is assigned to an available thread. It remains to design an appropriate mechanism for interleaving between rule matching and period detection. Period detection should not be too frequent since failed attempts may take up a considerable amount of time; it should not be too infrequent, either, since deriving facts with repeating patterns may also be costly. A natural way is to mimic the behaviour of serialised DatalogMTL materialisation: after each round of rule execution in which the set of facts derived in the previous round have been completely consumed, a period detection is performed. In our approach, this is captured by the notion of layered evaluation: after facts in the same layer have been concurrently consumed, a concurrent detector thread takes care of period identification.


Our approach to parallel DatalogMTL materialisation is formalised in Algorithms~\ref{algo:parallel_reasoning_period_detection}--\ref{algo:detector_thread_task}, which share the following global variables. $\mathcal D_0$ is the input dataset, which remains unchanged throughout the execution of the algorithms. $\mathcal D$ is finite part of the materialisation to be computed, and it grows as facts are derived and pushed into it. $\varrho_{\mathsf{left}}$ and $\varrho_{\mathsf{right}}$ are the left and right periods of the finite representation for the materialisation. $Q$ is a queue of tasks that are to be processed by different threads. $c$ is a counter that tracks the total number of unfinished tasks across all layers; moreover, for each layer $\ell$, counter $c_{\ell}$ tracks the number of unfinished tasks at that layer. $h$ is the largest layer index for which no derivation task remains to be done. $L$ is the largest possible layer index that has been reached so far in the materialisation process. Finally, $s$ records whether periods have been identified.

\begin{algorithm}[!b]
\DontPrintSemicolon
\LinesNumbered
\SetAlgoNoEnd
\SetAlgoNoLine
\caption{EnqueueFact $(F_\Delta,\ell)$}
\label{algo:enqueue_fact_task}
\SetKwInput{Input}{Input}
\SetKwInput{Output}{Output}
\SetKwInput{Global}{Global variables}

\Input {A fact $F_\Delta$ and a layer number $\ell$}

\vspace{1em}

\lIf{$\{F_\Delta\} \setminus \mathcal D  = \emptyset$}{\Return}

$\mathcal D \gets \mathcal D \cup \{F_\Delta\}$

Atomically publish the task as follows:


\hspace{1em} \lIf{$c_{\ell}$ \textnormal{is undefined}}{$c_{\ell}\gets 1$}

\hspace{1em} \lElse{$c_{\ell}\gets c_{\ell}+1$}

\hspace{1em} $c \gets c + 1$

\hspace{1em} $L \gets\max(L,\ell)$

$Q.\mathsf{enqueue}(\langle F_\Delta,\ell \rangle)$

\end{algorithm}

Given a bounded program $\Pi$, a bounded dataset $\mathcal D_0$, and the number of available worker threads $W$, Algorithm~\ref{algo:parallel_reasoning_period_detection} computes $\mathcal D$, $\varrho_{\mathsf{left}}$ and $\varrho_{\mathsf{right}}$ such that $(\mathcal D,\varrho_{\mathsf{left}},\varrho_{\mathsf{right}})$ finitely represents $\mathfrak C_{\Pi,\mathcal D_0}$. The algorithm first initialises the shared global variables in lines~\ref{alg:main:firstinit}--\ref{alg:main:secondinit}. Then, in lines~3--4, the algorithm constructs and publishes layer-0 tasks by calling Algorithm~\ref{algo:enqueue_fact_task}. Algorithm~\ref{algo:parallel_reasoning_period_detection} then asynchronously starts $W$ worker threads and one detector thread: the worker threads are responsible for deriving new facts, whereas the detector thread tries to identify periodic structures within the current materialisation. The worker and detector threads are implemented by Algorithms~\ref{algo:worker_thread_task} and~\ref{algo:detector_thread_task}, respectively. Algorithm~\ref{algo:parallel_reasoning_period_detection} finishes after all worker and detector threads terminate.

The initial facts, as well as facts derived later by the workers, are published through $\AlgName{EnqueueFact}$, detailed in Algorithm~\ref{algo:enqueue_fact_task}. Each call of the algorithm accepts a fact and its associated layer as input. If the fact is already present in $\mathcal D$, then the facts associated with it have already been processed, so the algorithm returns in line~1. Otherwise, the algorithm appends the fact to the materialisation in line~2. Then, the algorithm atomically updates the counters and the maximum layer index $L$ in lines~3--7, and it inserts the new task into the task queue in line~8. Note that the associated layer information for each task is important for correctly updating $c_{\ell}$, which is in turn crucial for interleaving fact derivation and period detection in the expected layered fashion.

\begin{algorithm}[!t]
\DontPrintSemicolon
\LinesNumbered
\SetAlgoNoEnd
\SetAlgoNoLine
\caption{WorkerThread $(i,\Pi)$}
\label{algo:worker_thread_task}

\SetKwInput{Input}{Input}
\SetKwInput{Output}{Output}
\SetKwInput{Global}{Global variables}

\Input {A thread identifier $i$ and a program $\Pi$}

\vspace{1em}

\While{$s = \mathsf{False}$}{
    \lIf{$Q = \emptyset$ \textbf{and} $c = 0$}{\Return}

    \lIf{$Q = \emptyset$ \textbf{and} $c > 0$}{\textbf{continue}}

    $\langle F_\Delta,\ell \rangle \gets Q.\mathsf{dequeue}()$

    $\Delta_{\mathsf{new}} \gets \Pi(\mathcal D  \myvdots  \{F_\Delta\})$


    \For{\textnormal{each fact} $F_{\mathsf{new}} \in \Delta_{\mathsf{new}}$}{
        \AlgName{EnqueueFact}$(F_{\mathsf{new}},\ell+1)$
    }

    Atomically complete the task as follows:

    \Indp
    $c_{\ell}\gets c_{\ell}-1$

    $c \gets c - 1$

    \While{$c_0=0$ \textbf{and} $h<L$ \textbf{and} $c_{h+1}=0$}{
        $h\gets h+1$
    }
    \Indm
}
    \end{algorithm}
    
Algorithm~\ref{algo:worker_thread_task} implements worker threads. Each call to the algorithm starts a new worker thread with identifier $i$ and enters a while loop in line~1. The algorithm terminates if $s$ becomes true, which means the periods have been identified and the finite representation is constructed. Otherwise, if there is no queued or pending task, the algorithm returns in line~2; if there is no task in the queue but some pending tasks, then the algorithm enters the next iteration of the loop, to await their outcomes. Reaching line~4 implies that the queue is nonempty. In this case, the algorithm first fetches a task from the queue in line~4, and then it applies the program $\Pi$ to $\mathcal D$ and $\Delta$ using the semina\"ive evaluation strategy, denoted as $\Pi(\mathcal D\myvdots\Delta)$, in line~5. More specifically, only rule instances applicable over $\mathcal D$ for which at least one instantiated body atom is not entailed by $\mathcal D\setminus\Delta$ are considered. In lines~6--7, each derived fact is  passed to $\AlgName{EnqueueFact}$ as a next layer fact, resulting in a fact-at-a-time propagation process. After all the derived facts are processed, the current task is completed, and so the algorithm updates the task counters in lines~9--10; and in lines~11--12 the algorithm advances $h$ across layers that have already been fully processed, until $h$ hits the current maximum layer index $L$, or it hits the first unstable layer for which fact derivation is still incomplete.

In parallel with fact propagation, a dedicated detector thread runs period identification, shown in Algorithm~\ref{algo:detector_thread_task}, and examines stable layers in increasing order. For each available layer $\ell_{\mathsf{d}}$, it copies the current $\mathcal D$, and invokes $\mathsf{Periods}$ for period identification. If this is successful, the algorithms stores the snapshot and two periods in $\mathsf{result}$ and flips $s$, allowing reasoning to terminate early; otherwise, it proceeds to the next stable layer. Once all worker threads terminate, the algorithm returns in line~4.


It remains to show that our approach computes correctly a finite representation of the materialisation. In order for our algorithms to be correct, accesses to the shared global variables must be linearisable, which can be ensured through using linearisable concurrent primitives. Theorem~\ref{maintheorem} states that our approach is correct. We provide a proof sketch here; full details are given in the technical supplement.

\newcommand{\periodsearchstate}[8]{%
\begin{tikzpicture}[
    x=1.05cm,
    y=0.9cm,
    >=Stealth,
    line cap=round,
    line join=round,
    font=\small
]

    \def\xleft{0}
    \def\xright{4.35}

    \draw[->, line width=0.5pt] (\xleft,0) -- (\xright,0);
    \node[below right=-1pt] at (\xright,0) {$t$};

    \draw[line width=0.5pt] (0.55,0) -- (0.55,0.28);
    \draw[->, line width=0.5pt] (0.00,0.14) -- (0.55,0.14);
    \node at (0.25,0.35) {$D_0$};

    \draw[line width=0.5pt] (4.00,0) -- (4.00,0.28);
    \draw[<->, line width=0.5pt] (0.55,0.14) -- (4.00,0.14);
    \node at (2.25,0.3) {$\gamma_{\mathsf R}$};

    \draw[line width=0.5pt] (#1,0) -- (#1,-0.32);
    \draw[line width=0.5pt] (#2,0) -- (#2,-0.32);
    \draw[<->, line width=0.5pt] (#1,-0.18) -- (#2,-0.18);
    \node[below=2pt] at ({(#1+#2)/2},-0.08) {$\varrho_3$};

    \draw[line width=0.5pt] (#3,0) -- (#3,-0.32);
    \draw[line width=0.5pt] (#4,0) -- (#4,-0.32);
    \draw[<->, line width=0.5pt] (#3,-0.18) -- (#4,-0.18);
    \node[below=2pt] at ({(#3+#4)/2},-0.08) {$\varrho_4$};

    \ifdim #5pt<0pt
    \else
        \draw[line width=0.5pt] (#5,0) -- (#5,-0.77);
        \draw[line width=0.5pt] (#6,0) -- (#6,-0.77);
        \draw[<->, line width=0.5pt] (#5,-0.73) -- (#6,-0.73);
        \node[below=2pt] at ({(#5+#6)/2},-0.61) {$#7$};
    \fi

    #8

\end{tikzpicture}%
}

\begin{figure*}[!ht]
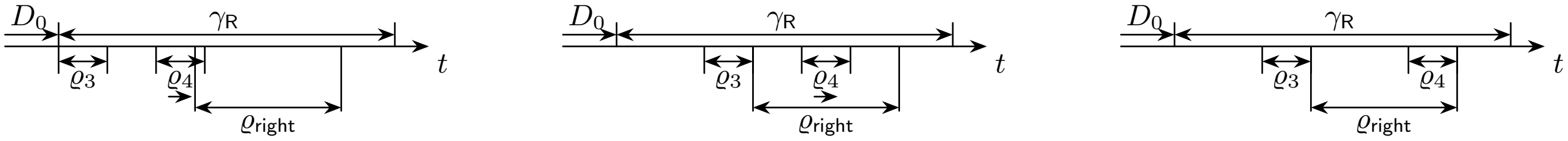
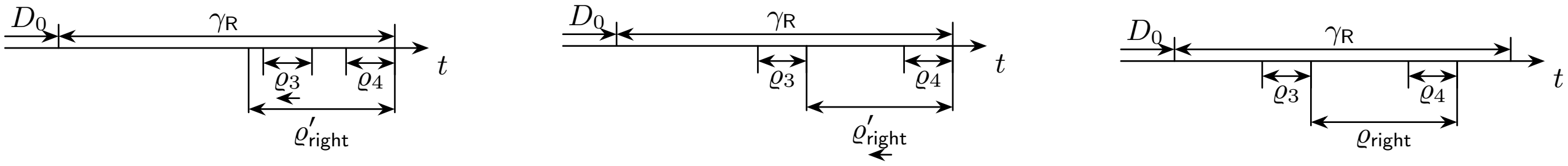

    \centering

    \begin{subfigure}[t]{0.98\textwidth}
        \centering

        \makebox[0.31\linewidth][c]{%
            \periodsearchstate
                {0.55}{1.05}
                {1.55}{2.05}
                {1.95}{3.45}
                {\varrho_{\mathsf{right}}}
                {
                    \draw[->, line width=0.5pt] (1.68,-0.6) -- (1.92,-0.6);
                }%
        }\hfill
        \makebox[0.31\linewidth][c]{%
            \periodsearchstate
                {1.45}{1.95}
                {2.45}{2.95}
                {1.95}{3.45}
                {\varrho_{\mathsf{right}}}
                {
                    \draw[->, line width=0.5pt] (2.58,-0.6) -- (2.82,-0.6);
                }%
        }\hfill
        \makebox[0.31\linewidth][c]{%
            \periodsearchstate
                {1.45}{1.95}
                {2.95}{3.45}
                {1.95}{3.45}
                {\varrho_{\mathsf{right}}}
                {}%
        }

        \caption{Original traversal-based algorithm}
        \label{fig:find_period_original}
    \end{subfigure}


    \begin{subfigure}[t]{0.98\textwidth}
        \centering

        \makebox[0.31\linewidth][c]{%
            \periodsearchstate
                {2.65}{3.15}
                {3.5}{4}
                {2.5}{4}
                {\varrho'_{\mathsf{right}}}
                {
                    \draw[<-, line width=0.5pt] (2.78,-0.6) -- (3.02,-0.6);
                }%
        }\hfill
        \makebox[0.31\linewidth][c]{%
            \periodsearchstate
                {2}{2.5}
                {3.5}{4}
                {2.5}{4}
                {\varrho'_{\mathsf{right}}}
                {
                    \draw[<-, line width=0.5pt] (3.13,-1.3) -- (3.37,-1.3);
                }%
        }\hfill
        \makebox[0.31\linewidth][c]{%
            \periodsearchstate
                {1.45}{1.95}
                {2.95}{3.45}
                {1.95}{3.45}
                {\varrho_{\mathsf{right}}}
                {}%
        }

        \caption{Optimised algorithm}
        \label{fig:find_period_opt}
    \end{subfigure}

    \caption{
        Comparison between the search processes of the original and optimised period identification algorithms.
    }
    \label{fig:period_identification_comparison}
\end{figure*}

\begin{theorem} \label{maintheorem}
\label{thm:parallel-algorithm-correct}

Algorithm~\ref{algo:parallel_reasoning_period_detection} terminates and computes a representation of the canonical interpretation $\mathfrak C_{\Pi,\mathcal D_0}$.

\end{theorem}

\noindent\textit{Proof sketch.}
Let $\mathfrak P^i$ be the interpretation represented by the first $i$ facts successfully inserted into $\mathcal D$, ordered by their linearisation points. We first establish materialisation correctness: by induction on $i$ we could prove $\mathfrak P^i\subseteq\mathfrak C_{\Pi,\mathcal D_0}$ for every finite $i$; by induction on $k$ we show that, for every $k$, there is a finite $i_k$ such that $T_\Pi^k(\mathfrak I_{\mathcal D_0})\subseteq\mathfrak P^{i_k}$. We next show that $\mathfrak P^{i_k}$ is eventually contained in a snapshot, whose facts are all sound. Hence, for every $k$, some snapshot satisfies
$ T_\Pi^k(\mathfrak I_{\mathcal D_0})
\subseteq\mathfrak P^{i_k}
\subseteq\mathfrak I_{\mathcal D_{\mathsf{snapshot}}}
\subseteq\mathfrak C_{\Pi,\mathcal D_0}$.
We then prove that period identification on snapshots satisfying these inclusions is sound and complete: every returned period configuration unfolds to $\mathfrak C_{\Pi,\mathcal D_0}$, and a snapshot containing a saturated interpretation admits the corresponding period configuration. Finally, we show that a saturated interpretation whose periodic unfolding is $\mathfrak C_{\Pi,\mathcal D_0}$ is reached after finitely many materialisation rounds. The algorithm therefore either reaches the fixpoint or obtains a snapshot from which the detector returns a correct periodic representation, and it would thus terminate in both cases.

\begin{algorithm}[!t]
\DontPrintSemicolon
\LinesNumbered
\SetAlgoNoEnd
\SetAlgoNoLine
\caption{DetectorThread $(\Pi)$}
\label{algo:detector_thread_task}

\SetKwInput{Input}{Input}
\SetKwInput{Output}{Output}
\SetKwInput{Global}{Global variables}

\SetKw{KwRet}{return}

\Input{A program $\Pi$}

\vspace{1em}


$\ell_{\mathsf{d}} \gets 1$

\While{$s = \mathsf{False}$}{

    Wait until $\ell_{\mathsf{d}} \leq h$, \textbf{or} all worker threads end


    \lIf{\textnormal{all worker threads end}}{\Return}
    $\mathcal D_{\mathsf{snapshot}} \gets \mathcal D$

    $(\varrho_{\mathsf{left}}, \varrho_{\mathsf{right}}) \gets \mathsf{Periods}(\Pi, \mathcal{D}_0, \mathcal{D}_{\mathsf{snapshot}})$ \;

    \If{\textnormal{periods are found}}{
        $\mathsf{result} \gets (\mathcal D_{\mathsf{snapshot}},
        \varrho_{\mathsf{left}},\varrho_{\mathsf{right}})$

        $s \gets \mathsf{True}$

        \Return
    }

    $\ell_{\mathsf{d}} \gets \ell_{\mathsf{d}} + 1$
}

\end{algorithm}

\subsubsection{Optimisation for Period Identification}


We focus on the period identification procedure $\mathsf{Periods}$, which checks whether an interpretation is saturated according to Definition~\ref{def:saturated}. Given $\mathcal D_{\mathsf{snapshot}}$, a faithful implementation following Definition~1, such as the implementation by MeTeoR, first computes the maximal interval $\varrho_{\max}$ containing $[t_{\mathcal D_0}^{-},t_{\mathcal D_0}^{+}]$ such that $\mathfrak{I}_{\mathcal D_{\mathsf{snapshot}}}$ satisfies $\Pi$ on $\varrho_{\max}$. It then searches for intervals $\varrho_1,\ldots,\varrho_4$ satisfying the conditions outlined in Definition~\ref{def:saturated}. If all four intervals are found, the corresponding left and right periods are returned; otherwise, the procedure returns a pair of empty intervals.

We describe right-period identification; the left-period case is symmetric. The search range for the right period is $\gamma_{\mathsf R}=[t_{\mathcal D_0}^{+},\varrho_{\max}^{+}]$. As illustrated in Fig.~\ref{fig:find_period_original}, the algorithm fixes $\varrho_3$ and repeatedly moves $\varrho_4$ one step to the right along the $(\Pi,\mathcal D_0)$-ruler until it reaches the boundary $\gamma_{\mathsf R}^+$; it then moves $\varrho_3$ one step to the right along $(\Pi,\mathcal D_0)$-ruler and repeats the scan. Once we find a pair $(\varrho_3,\varrho_4)$ such that
$\mathfrak{I}_{\mathcal{D}_{\mathsf{snapshot}}}\mid_{\varrho_3}$ is a shift of $\mathfrak{I}_{\mathcal{D}_{\mathsf{snapshot}}}\mid_{\varrho_4}$, the right period $\varrho_{\mathsf{right}}$ is identified.
Suppose that $\gamma_{\mathsf R}$ contains $n$ intervals induced by the $(\Pi,\mathcal D_0)$-ruler and that each candidate interval of length $2\mathsf{depth}(\Pi)$ contains $m$ such intervals. The original algorithm examines $O(n^2)$ candidate pairs, and comparing each pair costs $O(m)$, giving a total time complexity of $O(n^2m)$.


This traversal performs redundant comparisons until $\varrho_3^{+}=\varrho_{\mathsf{right}}^{-}$, where $\varrho_{\mathsf{right}}$ denotes the right period eventually identified. It may enumerate all candidate pairs if no period is found within $\gamma_{\mathsf R}$. By periodicity, if $\varrho_{\mathsf{right}}$ is identified, then every ruler-aligned interval $\varrho\subseteq\gamma_{\mathsf R}$ of the same length with $\varrho^->\varrho_{\mathsf{right}}^-$ is also a right period. Consequently, if a right period exists in $\gamma_{\mathsf R}$, there is one whose right endpoint is $\gamma_{\mathsf R}^+$. Our optimised search therefore fixes $\varrho_4$ at its rightmost position and moves $\varrho_3$ leftwards, as shown in Fig.~\ref{fig:find_period_opt}. We denote the period obtained from the first matching pair by $\varrho'_{\mathsf{right}}=(\varrho_3^+,\varrho_4^+]$. If no matching $\varrho_3$ is found, no right period exists in $\gamma_{\mathsf R}$. Otherwise, $\varrho_3$ and $\varrho_4$ are shifted synchronously to the left, thereby translating $\varrho'_{\mathsf{right}}$ leftwards, until the shift equivalence no longer holds. In the no-match worst case, the algorithm examines fewer than $n$ candidate positions, each requiring $O(m)$ time, and therefore runs in $O(nm)$ time.




Finally, the facts over each ruler-induced interval can be treated as a `character', turning the search for the first matching pair into a string-matching problem with a text of length $n$ and $\varrho_4$ as a pattern of length $m$. The Knuth--Morris--Pratt algorithm~\cite{DBLP:journals/siamcomp/KnuthMP77} preprocesses the pattern to record how its prefixes overlap with its suffixes. After a mismatch, this information moves the pattern directly to the next possible alignment without rechecking intervals that have already matched. We therefore apply KMP algorithm, reducing the search complexity from $O(nm)$ to $O(n+m)$.

\section{Evaluation}

\begin{table}[!b]
    \centering
    \setlength{\tabcolsep}{3pt}
    \renewcommand{\arraystretch}{1.25}
    \begin{tabular}{|c|c|c|c|c|}
    \hline
        & $\text{LUBM}_{t}$ & iTemporal & Meteorological & CRJH \\ \hline
        $|\Pi_{mtl}|$ & 29 & 3 & 2 & 12 \\ \hline
        $|\Pi_{no\_mtl}|$ & 56 & 8 & 2 & 5 \\ \hline
        $|\Pi|$ & 85 & 11 & 4 & 17 \\ \hline
        Recursive & Yes & Yes & No & Yes \\ \hline
        Periodic & Yes & No & No & Yes \\ \hline
        $|E|$ & 630.5K & 46.41K & 62.01M & 3255 \\ \hline
        $|I|$ & 1.426M & 30.62M & 62.48M & 446.6K \\ \hline
    \end{tabular}
    \caption{Dataset statistics}
    \label{tbl:dataset-statistics}
\end{table}

We evaluate our approach using MeTeoR, the state-of-the-art open source DatalogMTL reasoner implemented in Python, as the baseline. We first refactor MeTeoR into C++, and then implement the proposed approach on top of that. The experiments are designed to answer three questions: whether the refactored version is efficient, whether the proposed parallel techniques improve end-to-end reasoning performance, and whether the parallel algorithm scales with the number of worker threads. To this end, we use three public datasets together with one self-constructed dataset that is specifically designed to stress test period identification. The source
code of our implementation, as well as a representative subset of the datasets used, is detailed in the code and data supplement.

\begin{table*}[t]
\centering
\renewcommand{\arraystretch}{1.25}
\setlength{\tabcolsep}{4pt}

\begin{tabular}{|c|c|c||c|c||c|}
\hline
\multirow{2}{*}{Dataset}
& \multirow{2}{*}{MeTeoR}
& \multirow{2}{*}{MCPP}
& \multicolumn{2}{c||}{MCPP with Period Optimisation}
& \multirow{2}{*}{\shortstack{Parallel Algorithm\\(16 threads)}}\\
\cline{4-5}
&
&
& \hspace{1em}Serial\hspace{1em}
& Na\"ive Parallel (16 threads)
&\\
\hline

$\mathrm{LUBM}_{t}$ 
& 19.59K 
& 1.934K 
& 506.4 
& 101.9 
& \textbf{11.85} \\ 
\hline

iTemporal 
& 25.16K 
& 1.610K 
& 754.1 
& 452.7
& \textbf{104.2} \\ 
\hline

Meteorological 
& 217.5 
& 24.12 
& 17.14 
& 16.91 
& \textbf{5.789} \\ 
\hline

CRJH 
& 302.0K
& 13.19K 
& 56.14 
& 43.20
& \textbf{39.14} \\ 
\hline

\end{tabular}

\caption{Performance comparison between serial and parallel algorithms (runtimes are in seconds)}
\label{tbl:runtime}
\end{table*}

\begin{figure*}[t]
    \centering

    \makebox[0.025\linewidth][c]{%
        \raisebox{5em}{\rotatebox[origin=c]{90}{%
            \fontsize{9pt}{10.8pt}\selectfont Runtime (s)%
        }}%
    }%
        \begin{subfigure}[t]{0.227\linewidth}
            \centering
            \begin{tikzpicture}[runtimeplot]

                \draw[->] (0,0) -- (6.5,0);
                \draw[->] (0,0) -- (0,5.6);

                \foreach \y in {1.25,2.5,3.75,5}
                    \draw[gray!30] (0,\y) -- (6,\y);

                \node[left=2pt] at (0,0)    {0};
                \node[left=2pt] at (0,1.25) {15};
                \node[left=2pt] at (0,2.5)  {30};
                \node[left=2pt] at (0,3.75) {45};
                \node[left=2pt] at (0,5)    {60};

                \foreach \x/\lab in {
                    0.375/2,
                    0.750/4,
                    1.500/8,
                    3.000/16,
                    4.500/24,
                    6.000/32
                }
                    \node[below=2pt] at (\x,0) {\lab};
                    \node at (3.1,-1.15) {Thread};

                \draw[red!70!black, thick]
                    (0.375,4.4650) --
                    (0.750,2.5592) --
                    (1.500,1.5167) --
                    (3.000,0.9875) --
                    (4.500,0.9592) --
                    (6.000,0.9133);

                \foreach \x/\y in {
                    0.375/4.4650,
                    0.750/2.5592,
                    1.500/1.5167,
                    3.000/0.9875,
                    4.500/0.9592,
                    6.000/0.9133
                }
                    \filldraw[red!70!black] (\x,\y) circle (1.8pt);

            \end{tikzpicture}
            \caption{$\mathrm{LUBM}_{t}$}
            \label{fig:thread_num_lubm}
        \end{subfigure}
        \hfill
        %
        \begin{subfigure}[t]{0.227\linewidth}
            \centering
            \begin{tikzpicture}[runtimeplot]

                \draw[->] (0,0) -- (6.5,0);
                \draw[->] (0,0) -- (0,5.6);

                \foreach \y in {1.25,2.5,3.75,5}
                    \draw[gray!30] (0,\y) -- (6,\y);

                \node[left=2pt] at (0,0)    {0};
                \node[left=2pt] at (0,1.25) {150};
                \node[left=2pt] at (0,2.5)  {300};
                \node[left=2pt] at (0,3.75) {450};
                \node[left=2pt] at (0,5)    {600};

                \foreach \x/\lab in {
                    0.375/2,
                    0.750/4,
                    1.500/8,
                    3.000/16,
                    4.500/24,
                    6.000/32
                }
                    \node[below=2pt] at (\x,0) {\lab};
                    \node at (3.1,-1.15) {Thread};

                \draw[blue, thick]
                    (0.375,4.9425) --
                    (0.750,2.5817) --
                    (1.500,1.4025) --
                    (3.000,0.8683) --
                    (4.500,0.7884) --
                    (6.000,0.7681);

                \foreach \x/\y in {
                    0.375/4.9425,
                    0.750/2.5817,
                    1.500/1.4025,
                    3.000/0.8683,
                    4.500/0.7884,
                    6.000/0.7681
                }
                    \filldraw[blue] (\x,\y) circle (1.8pt);

            \end{tikzpicture}
            \caption{iTemporal}
            \label{fig:thread_num_itemporal}
        \end{subfigure}
        \hfill
        %
        \begin{subfigure}[t]{0.227\linewidth}
            \centering
            \begin{tikzpicture}[runtimeplot]

                \draw[->] (0,0) -- (6.5,0);
                \draw[->] (0,0) -- (0,5.6);

                \foreach \y in {1.25,2.5,3.75,5}
                    \draw[gray!30] (0,\y) -- (6,\y);

                \node[left=2pt] at (0,0)    {0};
                \node[left=2pt] at (0,1.25) {6};
                \node[left=2pt] at (0,2.5)  {12};
                \node[left=2pt] at (0,3.75) {18};
                \node[left=2pt] at (0,5)    {24};

                \foreach \x/\lab in {
                    0.375/2,
                    0.750/4,
                    1.500/8,
                    3.000/16,
                    4.500/24,
                    6.000/32
                }
                    \node[below=2pt] at (\x,0) {\lab};
                    \node at (3.1,-1.15) {Thread};

                \draw[green!50!black, thick]
                    (0.375,4.2021) --
                    (0.750,2.5396) --
                    (1.500,1.6823) --
                    (3.000,1.2060) --
                    (4.500,1.1673) --
                    (6.000,1.1298);

                \foreach \x/\y in {
                    0.375/4.2021,
                    0.750/2.5396,
                    1.500/1.6823,
                    3.000/1.2060,
                    4.500/1.1673,
                    6.000/1.1298
                }
                    \filldraw[green!50!black] (\x,\y) circle (1.8pt);

            \end{tikzpicture}
            \caption{Meteorological}
            \label{fig:thread_num_meteorological}
        \end{subfigure}
        \hfill
        %
        \begin{subfigure}[t]{0.227\linewidth}
            \centering
            \begin{tikzpicture}[runtimeplot]

                \draw[->] (0,0) -- (6.5,0);
                \draw[->] (0,0) -- (0,5.6);

                \foreach \y in {1.25,2.5,3.75,5}
                    \draw[gray!30] (0,\y) -- (6,\y);

                \node[left=2pt] at (0,0)    {0};
                \node[left=2pt] at (0,1.25) {20};
                \node[left=2pt] at (0,2.5)  {40};
                \node[left=2pt] at (0,3.75) {60};
                \node[left=2pt] at (0,5)    {80};

                \foreach \x/\lab in {
                    0.375/2,
                    0.750/4,
                    1.500/8,
                    3.000/16,
                    4.500/24,
                    6.000/32
                }
                    \node[below=2pt] at (\x,0) {\lab};
                    \node at (3.1,-1.15) {Thread};

                \draw[orange!65!black, thick]
                    (0.375,2.9250) --
                    (0.750,3.0500) --
                    (1.500,2.8862) --
                    (3.000,2.4463) --
                    (4.500,2.9000) --
                    (6.000,4.5600);

                \foreach \x/\y in {
                    0.375/2.9250,
                    0.750/3.0500,
                    1.500/2.8862,
                    3.000/2.4463,
                    4.500/2.9000,
                    6.000/4.5600
                }
                    \filldraw[orange!65!black] (\x,\y) circle (1.8pt);

            \end{tikzpicture}
            \caption{CRJH}
            \label{fig:thread_num_crjh}
        \end{subfigure}

    \caption{Scalability of the parallel algorithm with different numbers of worker threads.}
    \label{fig:thread_num_scalability}
\end{figure*}
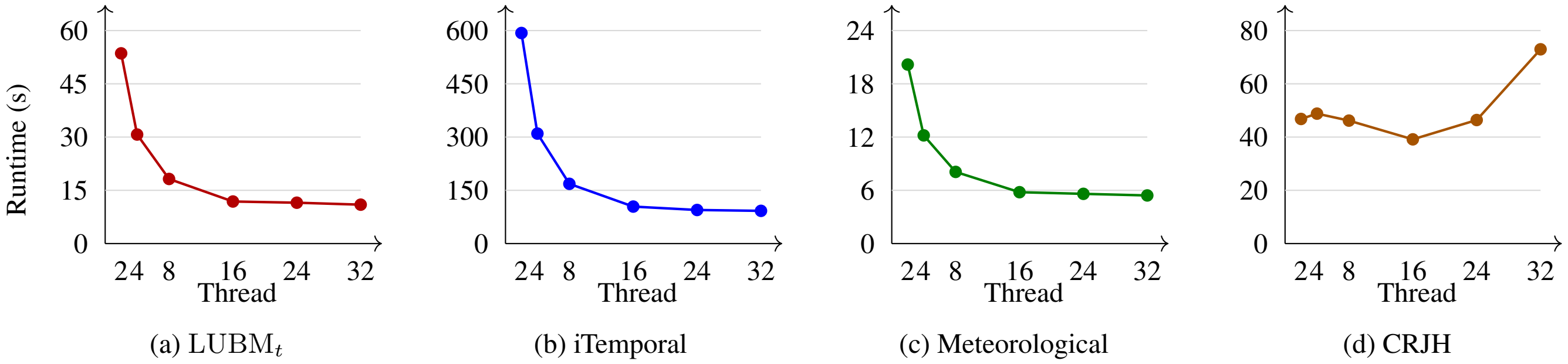

\subsubsection{Benchmarks}
$\text{LUBM}_{t}$~\cite{DBLP:conf/aaai/WangHWG22} is a temporal extension of the classical LUBM benchmark~\cite{DBLP:journals/ws/GuoPH05LUBM}. The iTemporal dataset is generated by the temporal benchmark generator developed by~\citet{DBLP:conf/icde/BellomariniNS22}. Its rule program is highly recursive and contains 11 rules. The Meteorological dataset~\cite{Weather} contains long-term meteorological observation records. These datasets were collected and released by~\citet{DBLP:conf/aaai/WangZWWWC025}; we use their original versions without modification. In addition, we use our self-constructed CRJH dataset to evaluate period identification under more complex temporal structures. Derived from real-world train timetables, CRJH exhibits a period length of 1,440 time units, which is substantially longer than those of the other datasets.

The statistics of the datasets are shown in Table~\ref{tbl:dataset-statistics}. Here, $|\Pi_{mtl}|$ and $|\Pi_{no\_mtl}|$ are the numbers of rules that contain and do not contain temporal operators, respectively; $|E|$ denotes the number of explicitly given facts, and $|I|$ denotes the number of facts in the saturated interpretation. In general, the ratio between $|I|$ and $|E|$ reflects the degree of recursion of the rule program: a larger ratio usually indicates that more facts must be derived through recursive reasoning. The four datasets therefore cover a broad spectrum of scenarios: iTemporal is highly recursive, $\text{LUBM}_{t}$ is moderately recursive with a relatively large rule set, Meteorological is essentially non-recursive, and CRJH is designed to stress test period identification under long and irregular temporal patterns. This diversity allows us to evaluate not only raw runtime, but also the robustness of the proposed techniques across different workload structures.

\subsubsection{Experimental Setup}

All experiments are conducted on a server equipped with 256GB memory and an Intel(R) Xeon(R) 6982P-C processor running Fedora Linux 40, kernel version 6.10.10-200.fc40.x86\_64. We conduct two groups of experiments. The first group compares the serial and parallel variants in terms of end-to-end runtime. The second group studies scalability by varying the number of worker threads in the parallel algorithm on four datasets. All reported runtimes are averages over three runs. The corresponding results are reported in Table~\ref{tbl:runtime} and Figs.~\ref{fig:thread_num_scalability} respectively.

\subsubsection{Performance Comparison}

Table~\ref{tbl:runtime} compares five configurations. The C++ refactoring of MeTeoR is denoted MCPP. The configurations grouped under MCPP with Period Optimisation use the optimised period-identification procedure: Serial uses serial materialisation and Na\"ive Parallel (16 threads) uses a straightforward fact-parallel strategy that do not concurrently perform fact derivation and period detection. Parallel Algorithm (16 threads) is our optimised algorithm outlined in the previous section.

Several conclusions can be drawn from Table~\ref{tbl:runtime}. First, the C++ refactoring substantially improves performance. On $\text{LUBM}_{t}$, it yields a speedup of approximately $10\times$ over MeTeoR, with similarly large improvements on the other datasets. MCPP therefore provides a stronger baseline for evaluating the algorithmic optimisations. Second, our Parallel Algorithm achieves the best end-to-end runtime on all four datasets. On $\text{LUBM}_{t}$, it is approximately $163\times$ faster than MCPP and more than $8\times$ faster than Na\"ive Parallel (16 threads), demonstrating the benefit of the proposed approach. It also achieves speedups of approximately $15\times$ and $4\times$ over MCPP on iTemporal and Meteorological, respectively. Its advantage over Na\"ive Parallel is smaller on CRJH, where period identification accounts for most of the workload. Third, the Serial configuration isolates the benefit of the optimised period-identification algorithm. It achieves a speedup of approximately $3.8\times$ on $\text{LUBM}_{t}$ and more than $200\times$ on CRJH. The much larger improvement on CRJH shows that avoiding redundant candidate comparisons becomes more beneficial as the period search space grows.
\subsubsection{Scalability Study}

The scalability experiment evaluates how the proposed algorithm behaves as the number of worker threads increases. We conduct this experiment on all four datasets listed above. The results are presented in Fig.~\ref{fig:thread_num_scalability}.

From 2 to 8 threads, with $4\times$ the threads, $\text{LUBM}_{t}$, iTemporal, and Meteorological achieve speedups of approximately $2.9\times$, $3.5\times$, and $2.5\times$, respectively. Beyond that, synchronisation, memory access, and sequential components reduce the marginal gains. Indeed, from 2 to 32 threads, the runtime improves by approximately $4.9\times$, $6.4\times$, and $3.7\times$ on $\text{LUBM}_{t}$, iTemporal, and Meteorological, respectively. While the results show that the algorithm scales effectively on materialisation-intensive workloads, CRJH benefits less and may even regress at higher thread counts since period detection is the dominant source of inefficiency for CRJH, and the worker threads start to compete with the detector thread when the thread count is high.

\section{Conclusion}

We present a parallel reasoning algorithm for recursive DatalogMTL programs that allows rule matching and period detection to run concurrently. Experiments show that our approach substantially outperforms previous algorithms and scales well with the number of threads. In future, we shall consider parallelising period detection, which is nontrivial as it involves many operations that are inherently sequential.

\section{Acknowledgements}

This work was generously funded by National Natural Science Foundation of China under grant number 62676246 and National Science and Technology Major Project of China under grant number 2025ZD1600800. We thank the anonymous reviewers for their constructive comments that helped greatly in shaping the final version of this paper.

\bibliography{aaai2027_simplified}

\end{document}